%% file: main.tex
\documentclass[preprint,12pt]{elsarticle}
\usepackage{amsmath,amssymb,array,booktabs,graphicx,xcolor}
\usepackage{lmodern,microtype}
\usepackage{xurl}
\usepackage[colorlinks=true,linkcolor=blue!55!black,citecolor=blue!55!black,urlcolor=blue!55!black]{hyperref}
\usepackage[capitalise,noabbrev]{cleveref}
\hypersetup{pdfauthor={Kourosh Shahnazari},pdfsubject={Sharif University of Technology}}
\input{tables/values}
\input{tables/posthoc_values}
\graphicspath{{figures/}{tables/}}
\newcommand{\pct}{\%}
\newcommand{\panel}[4]{\begin{figure}[!htbp]\centering
\includegraphics[width=#1\linewidth]{#2}\caption{#3}\label{#4}\end{figure}}
\newcommand{\paperTable}[3]{\begin{table}[tbp]\centering\small\caption{#2}\label{#3}
\setlength{\tabcolsep}{4pt}#1\end{table}}
\begin{document}
\begin{frontmatter}
\title{Learned Rhythmic Transport for Compact Persian Poetic Meter Recognition}
\author{Kourosh Shahnazari}
\affiliation{op={},organization={Sharif University of Technology}}
\begin{abstract}
Recognizing Persian poetic meter from writing requires recovering regularities in syllable weight from a script that leaves many short vowels implicit. We present GeoMeter, a character-level classifier that learns a monotone phase coordinate and pools contextual features onto a fixed rhythmic grid. On \TestRows{} hemistichs labeled by Ganjoor, GeoMeter Large achieved \LargeWf\pct{} weighted F1 and \LargeMf\pct{} macro F1 with \LargeParams{} parameters. Text-only ParsBERT achieved \TextWf\pct{} and \TextMf\pct{}, respectively, with \ParameterRatio{} times as many parameters. The 95\pct{} poet-block interval for the weighted-F1 difference favored ParsBERT by 0.240 to 0.378 percentage points. The macro-F1 interval spanned zero. In a matched full-data factorial with one training seed, learned pooling and three-teacher distillation each improved development weighted F1 under both levels of the other factor. Performance declined sharply for meters with little training data. The results quantify the recognition cost of replacing a pretrained encoder with a compact classifier that operates directly on written verse.
\end{abstract}
\end{frontmatter}

\section{Introduction}
Meter gives Persian verse a regular pattern of syllable weights. Recovering that pattern from written hemistichs would make it easier to index large poetry collections, retrieve examples of rare meters, and compare the formal choices of poets. The task is difficult because Persian orthography leaves many short vowels unwritten. The same sequence of letters can therefore support more than one pronunciation and, in context, more than one metrical interpretation.

Shahrestani and Haghir Chehreghani \cite{shahrestani2025} showed that a pretrained Persian language model can recognize meter from text with high accuracy. A large encoder has ample capacity for lexical and morphological cues. Much of the evidence required for meter, however, concerns how local patterns recur across a line. A character model could exploit that regularity if it learned where to place contextual features along a common rhythmic coordinate.

GeoMeter learns such a coordinate by assigning a positive increment to each character position. Cumulative normalization preserves the order of the line, and Gaussian pooling lets each latent event draw on several nearby features. The classifier combines these events with ordinary position and whole-line summaries. We measure the accuracy and parameter trade-off against a matched text-only ParsBERT baseline, then cross learned pooling with three-teacher distillation to estimate their separate contributions. Performance by meter frequency, confidence and input length identifies where compact recognition is most useful.

\section{Related work}
\subsection{Persian meter and the orthographic signal}
Persian quantitative meters constrain patterns of syllable weight across a hemistich. Elwell-Sutton's description groups recurrent patterns found in classical verse \cite{elwellsutton1976}. Comparative work distinguishes quantitative structures across Arabic, Persian, and Urdu \cite{deo2011}, while a metrical-strength analysis argues that relative strength depends on the configuration of onsets across the line \cite{mahdavimazdeh2023}. These accounts motivate a model that can reorganize ordered evidence at the scale of a full hemistich. We use this line-scale structure to motivate the representation and retain the established metrical categories as the classification targets.

Persian orthography commonly omits short vowels, including the linking vowel in many ezafe constructions. A text-to-quantity pipeline must resolve these details or retain alternatives. Mojiry and Minaei-Bidgoli combined syllabification rules and lexical lookup with a finite template inventory \cite{mojiry2008}. Mahmudi and Veisi's survey of related work documents a later Persian method that applies a CNN to ezafe detection before matching meter templates \cite{mahmudi2023}. Persian grapheme-to-phoneme research treats ezafe and homographs as separate evaluation problems \cite{rahmati2024}. Other meter classifiers use acoustic features extracted from spoken poems \cite{hamidi2009,hamidi2011}. Such features answer a modality-specific question because the pronunciation is already present in the input.

Computational resources for Persian poetry include lexical analyses of classical poems and annotated corpora for studying poetic style and history \cite{asgari2013,raji2024}. For meter recognition, Shahrestani and Haghir Chehreghani assembled P3R and compared written, phonemic and fused inputs \cite{shahrestani2025}. Their Strategy VII weighted F1 was 96.997\% for text-only ParsBERT and 97.171\% for text plus phonemes on P3R. ParsBERT provides a pretrained Persian contextual encoder \cite{farahani2021}. We use the authors' direct-text configuration as the primary model-family comparison on Ganjoor and report the phoneme-assisted configuration as a separate modality. The published P3R scores remain tied to the original task and evaluation.

\subsection{Scansion and meter recognition in other languages}
Scansion assigns metrical structure within a line. Meter recognition assigns a pattern identity to a line or poem. Feature-based and recurrent scansion models for English and Spanish illustrate the first task and the value of character sequences when pronunciation cues vary \cite{agirrezabal2017}. For Arabic, deep bidirectional recurrence and the MetRec dataset address poem-level meter classification \cite{alshaibani2020,metrec2020}, and related recurrent models address meter classification and diacritization \cite{abandah2022}. Sanskrit meter recognition also includes systems that derive syllable quantities and match a documented pattern inventory \cite{terdalkar2023}. These works help separate representation choice from prediction granularity. Each evaluation therefore has a language-specific label inventory and prediction unit.

\subsection{Sequence representation and efficient supervision}
Character CNNs learn text representations without a wordpiece inventory \cite{zhang2015,conneau2017}. Residual blocks support deeper feature extraction \cite{he2016}, and increasing dilation extends temporal context without enlarging a convolutional kernel \cite{yu2016}. Learned position representations provide another way to encode order \cite{shaw2018}. Beyond the discrete position embeddings, GeoMeter learns a cumulative coordinate on which it pools neighboring contextual features into latent events.

Duration prediction and alignment have been developed extensively for speech synthesis. FastSpeech expands a phoneme sequence using predicted durations \cite{ren2019}. Non-Attentive Tacotron uses Gaussian upsampling around learned durations \cite{shen2020}. Differentiable dynamic time warping provides an alignment loss between sequences \cite{cuturi2017}. GeoMeter adapts ordered, duration-like coordinates and Gaussian aggregation to a discriminative task with a fixed-width latent grid. The meter loss determines the latent phase directly from the orthographic input.

Distillation uses a teacher's graded evidence across classes \cite{hinton2015}. It can benefit students without requiring a different architecture \cite{furlanello2018}. DistilBERT and TinyBERT reduce the size of pretrained Transformers through transfer between language models \cite{sanh2019,jiao2020}. GeoMeter trains a character encoder from the pooled logits of three text-based teachers. The eight highest probabilities and the remaining mass transmit the strongest class alternatives while keeping the target compact.

\section{Task and corpus}
\subsection{Input and label space}
Let a hemistich be an ordered string \(x=(x_0,\ldots,x_{L-1})\) and its Ganjoor meter annotation be \(y\in\mathcal{Y}\). We predict \(p(y\mid x)\) using a single normalized written line. Ganjoor prosodic annotations are the authoritative ground-truth labels throughout the study \cite{ganjoor}. The primary results use the raw source meter identity. Canonical pattern equivalences support an additional view in which documented aliases map to the same nominal pattern. The classifier has a distinct raw-label output for each source ID, including nominal aliases.

The corpus preparation selects complete poetic couplets with one resolved Ganjoor meter and uses each hemistich as a separate model input. The GeoMeter tokenizer applies NFC, folds the source Yeh and Kaf variants to Persian code points, replaces characters outside the character inventory with spaces, and collapses whitespace. It truncates the resulting sequence at 160 encoded positions and reserves zero for padding. Length masks exclude padding from convolutional updates, pooling and global summaries. The ParsBERT reproduction tokenizes the same source hemistichs with the authors' pretrained tokenizer.

\subsection{Corpus preparation and experimental roles}
Training used 2,181,518 hemistichs. We selected model weights on 31,582 development lines and fitted confidence temperatures on 9,244 calibration lines. The historical test contains \TestRows{} hemistichs covering 95 source meter IDs and 88 canonical patterns. The expanded metrics are retrospective calculations on the saved outputs of that evaluation.

\paperTable{\input{tables/cohorts.tex}}{Hemistich counts by training and evaluation set.}{tab:cohorts}

\section{GeoMeter architecture}
\subsection{Character representation and convolution}
The written hemistich enters an embedding layer with learned position features. The positional terms encode distance from the left and right boundaries and relative progress within the line. Four residual width-three convolutional layers use dilations 1, 2, 4 and 8. They transform the embedded sequence into contextual character states \(\mathbf h_i \in \mathbb R^C\). Padding masks are applied through the stack. GeoMeter Compact uses \(C=40\), and Large uses \(C=73\). Both use the same event-pooling structure.

\panel{.99}{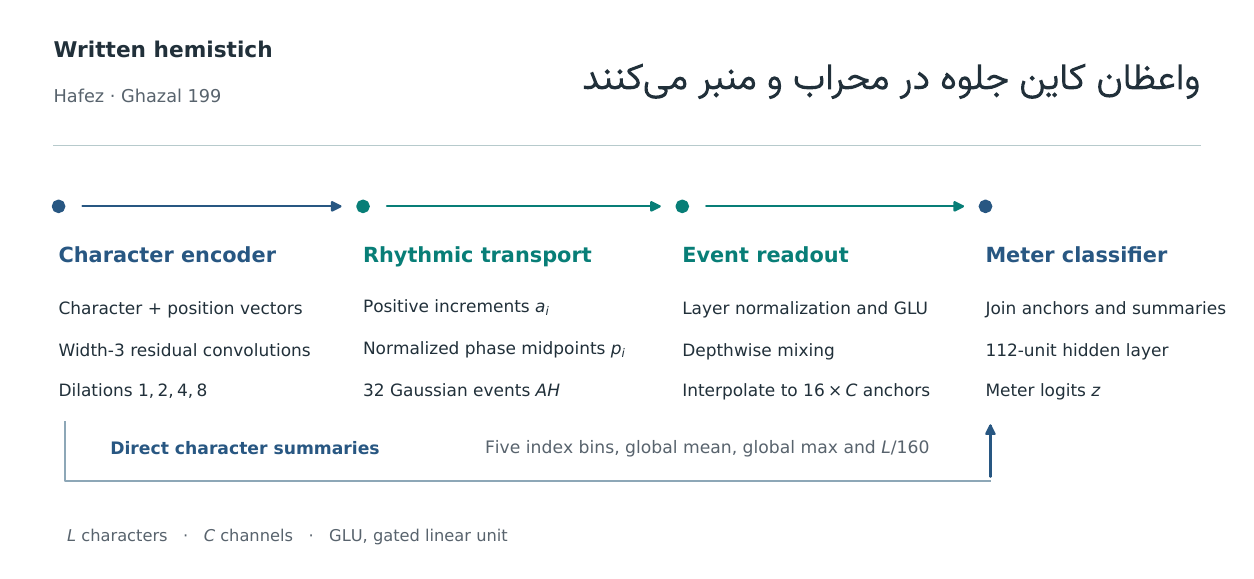}{Gaussian GeoMeter. A hemistich by Hafez illustrates the input. Four residual convolutional blocks contextualize character features. The learned phase then orders the features for Gaussian pooling into 32 events. Gated event mixing precedes interpolation to 16 anchors. The classifier also receives direct position and whole-line summaries.}{fig:architecture}
\paperTable{\input{tables/model_topology.tex}}{Architectures used for the parameter-efficient comparison and factorial control. The parameter total includes unused clock or selection scalars when retained by the shared implementation.}{tab:topology}

\subsection{Learned rhythmic transport}
Let \(E_{\mathrm{char}}\) denote the character embedding and \(P_0,\ldots,P_{32}\) the shared positional vectors. For zero-based character index \(i\), the initial state is
\begin{equation}
 h_i^{(0)}=E_{\mathrm{char}}[x_i]+\tfrac12\bigl(P_{\min(i,32)}-P_{\min(L-1-i,32)}+
 P_{\lfloor 32i/L\rfloor}\bigr).
\end{equation}
Each dilated block produces \(H^{(j)}=H^{(j-1)}+\tfrac12\operatorname{GELU}
(\mathrm{Conv}_{3,d_j}(H^{(j-1)}))\), with \(d_j\in(1,2,4,8)\) in order. The implementation zeros padded positions after the embedding and after each residual update. We use \(\mathbf h_i\) for the final valid state at position \(i\).

For a valid character position \(i\), the Gaussian model estimates a positive increment
\begin{equation}
a_i=\operatorname{softplus}(\mathbf w_c^\top\mathbf h_i+b_c)+0.1,
\qquad m_i=\frac{a_i}{\sum_{j=0}^{L-1}a_j}.
\end{equation}
The normalized mass accumulates from the start of the line. The center phase of position \(i\) is
\begin{equation}
p_i=\sum_{j<i}m_j+\frac{m_i}{2}.
\end{equation}
Strict positivity implies that adjacent phase midpoints are ordered,
\(p_{i+1}-p_i=(m_i+m_{i+1})/2>0\). Normalization bounds them in \((0,1)\) regardless of input length. The increments are contextual allocation weights. The classifier receives no syllable or timing targets for these increments.
For event bin \(k\) of \(K\), Gaussian weights aggregate the character states in learned phase:
\begin{align}
g_{ki}&=\exp\{-0.65[Kp_i-(k+\tfrac12)]^2\},\qquad 0\leq k<K,\\
A_{ki}&=\frac{g_{ki}}{\max(10^{-8},\sum_j g_{kj})}, \qquad
\mathbf e_k=\sum_i A_{ki}\mathbf h_i .
\end{align}
The sum in the denominator runs over valid characters. Except where the numerical floor applies, each row of \(A\) sums to one. The resulting weighted averages \(E_{\mathrm{evt}}=AH\) can draw on several neighboring characters at each of the \(K=32\) event locations.

The event block applies layer normalization to \(E_{\mathrm{evt}}\), yielding \(V\). A linear map splits into \(U,G\in\mathbb R^{32\times C}\). The mixed event sequence is
\(\widetilde V=V+U\odot\sigma(G)+\operatorname{DWConv}_{3}(V)\), where the depthwise convolution spans adjacent bins. Linear interpolation with half-pixel indexing reduces \(\widetilde V\) to \(16\times C\) anchors. The readout concatenates their flattened values, five index-based means, global mean and maximum summaries, and \(L/160\). With layer normalization, a 112-unit GELU layer and dropout of 0.10, the head emits raw logits. The predicted label is the maximal logit among classes observed in optimization.

The exploratory adaptive model computes exact intersections between the character-mass intervals and uniform event bins, then mixes the locally processed resolutions before classification. The fixed-clock factorial CNN retains the convolutional front end, event block and readout. Its event pooling uses character-index bins. \Cref{fig:transport} isolates the Gaussian construction underlying Compact and Large.

\panel{.99}{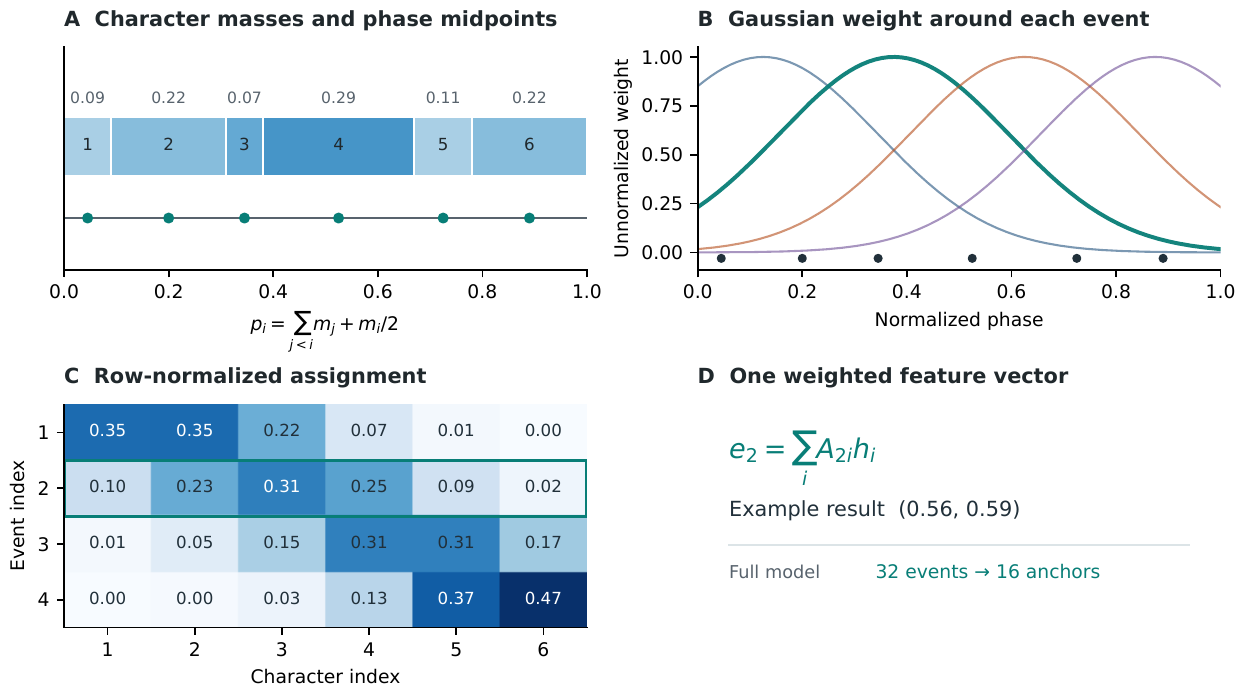}{Gaussian rhythmic transport for six illustrative characters and four event locations. The upper panels show how positive masses set midpoint phases and how event kernels weight nearby phases. The lower panels show the normalized assignment matrix and the weighted feature vector for its highlighted row. The classifier uses 32 events and 16 anchors.}{fig:transport}

\subsection{Multi-teacher objective}
The teacher ensemble combines ProsodicEncoder, Rhythm32 and Dilated CNN with weights \(0.50\), \(0.25\) and \(0.25\). Write \(\mathbf z^{(j)}\) for the teacher logits and \(\tau=2\) for the training temperature. The target distribution is
\begin{equation}
\mathbf q=\operatorname{softmax}\!\left(\tau^{-1}\sum_{j=1}^{3}\alpha_j\mathbf z^{(j)}\right).
\end{equation}
Teacher and student logits are masked to the training-supported label set. We retain the teacher distribution's eight largest entries and collapse the remaining mass into one bin. For the student distribution \(p_\tau\), \(S\) denotes the eight selected teacher indices and \(q_\ast=1-\sum_{c\in S}q_c\) the residual mass. The following loss is averaged over the batch.
\begin{equation}
\mathcal L=-\log p_1(y)+0.25\,\tau^2
  \left[-\sum_{c\in S}q_c\log p_\tau(c)
  -q_\ast\log\!\left(1-\sum_{c\in S}p_\tau(c)\right)\right].
\end{equation}
The eight retained teacher probabilities are stored in half precision, with the residual clipped to its admissible range. Both distilled students receive identical targets. The hard-label controls minimize \(-\log p_1(y)\) alone.

\panel{.99}{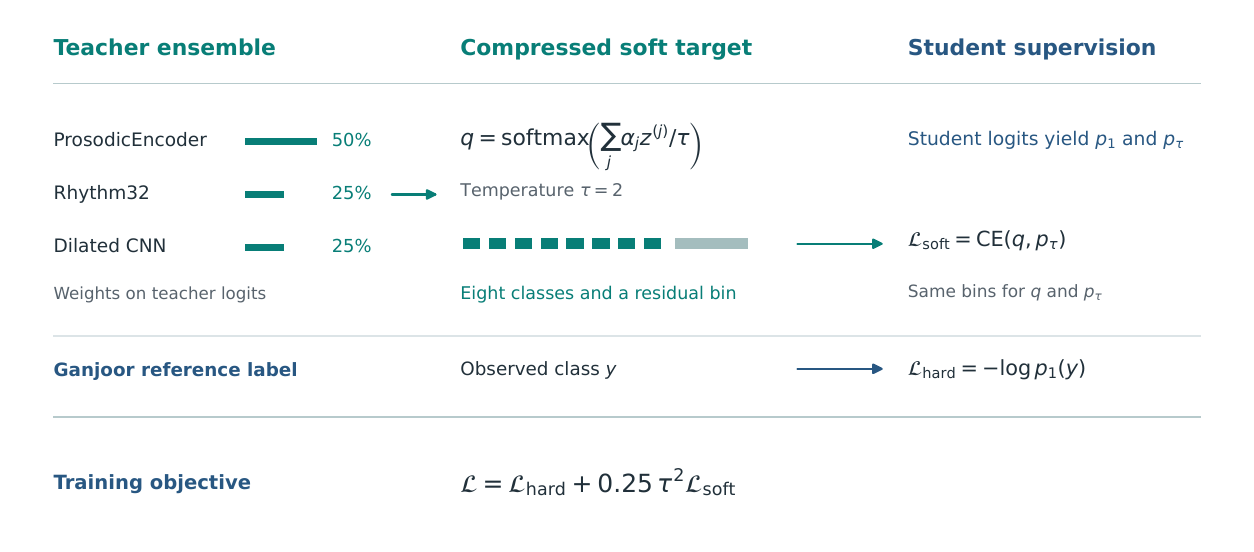}{Distillation from three teachers. Their weighted logits define a temperature-two target over eight selected classes and a residual bin. The objective combines a hard-label cross-entropy at unit temperature with a soft cross-entropy on the coarsened distribution.}{fig:distill}

\section{Experimental setup}
\subsection{Model fitting and comparisons}
We fitted GeoMeter Large and Compact with seeds 71, 113 and 193, and evaluated one rank-constrained fit. The three teachers were evaluated as individual predictors and as a logit ensemble. Micro-CNN provides a smaller convolutional comparison. The raw-label results appear in \cref{tab:benchmark}.

The text-only reproduction of Shahrestani and Haghir Chehreghani used ParsBERT's pretrained weights and tokenizer, a 128-wordpiece maximum and a 176-slot classifier. We trained seed 71 for 13 epochs with AdamW, an effective batch size of 128, three epochs of linear warmup to \(10^{-5}\), zero weight decay and unit-norm gradient clipping. The last epoch achieved the highest development weighted F1. The text-plus-phoneme variant provides a second benchmark. The paired comparisons use the text-only variant.

To isolate the effect of the representation from the effect of distillation, we crossed character-index pooling and Gaussian phase-based pooling with hard-label and distilled training. Each cell used width 40, seed 71, 149,325 total parameters, batches of 768 and 24 epochs. For each cell, we selected the weights with the highest development weighted F1.

\subsection{Scoring and statistical inference}
For a meter \(c\), precision is \(TP_c/(TP_c+FP_c)\), recall is \(TP_c/(TP_c+FN_c)\), and F1 is \(2TP_c/(2TP_c+FP_c+FN_c)\). Undefined class quantities take value zero. Macro measures average over classes with at least one test reference. Support-weighted measures weight classes by their numbers of reference lines. Predictions for classes without reference support still contribute errors. The test denominator includes every abstention. Top-1 accuracy equals ordinary accuracy and weighted recall, and balanced accuracy equals macro recall. Micro F1 also equals accuracy for ordinary predictions at full coverage. Canonical top-\(k\) uses the recorded ranks after pooling probabilities across equivalent labels for neural predictors, or the recorded canonical template ranks for the adaptations.

We drew 10,000 paired bootstrap resamples at the poem and poet levels. Each sampled block contributes all its test hemistichs. Within each replicate we use the same resampled blocks for both models and average the seed-specific statistics for models with multiple fits. We applied the Holm procedure within each family of contrasts \cite{holm1979}. The added contrasts examine weighted precision, macro precision and macro recall as a separate family of nine tests for each block design. The intervals are conditional on the fitted models, including a single text-only ParsBERT seed. Standard deviations across GeoMeter seeds describe variability in fitting. We measured latency and throughput at batch sizes of 1, 32 and 128 on the same workstation for the compact predictors.

\paperTable{\input{tables/posthoc_fidelity.tex}}{Evidence and reproduction scope for published methods. The common Ganjoor benchmark and published evaluations use their respective input modalities and evaluation sets.}{tab:protocols}

\section{Results}
\subsection{Recognition accuracy and model size}
GeoMeter Large reached \LargeWf\pct{} weighted F1 and \LargeMf\pct{} macro F1 on the protected cohort. The text-only ParsBERT reproduction reached \TextWf\pct{} and \TextMf\pct{}. Its parameter count was \ParameterRatio{} times that of Large. The Large--ParsBERT difference was \(-\WfGap\) percentage points in weighted F1. The 95\pct{} poet-block interval was \([\WfLower,\WfUpper]\) points, with Holm-adjusted \(p=\WfP\). The macro F1 difference was \(\MfGap\) points, with interval \([\MfLower,\MfUpper]\) and adjusted \(p=\MfP\). The macro interval includes zero.

Relative to Large's top-1 error rate, the text-only comparator reduced errors by \ErrReduction\pct{}.

\paperTable{\input{tables/benchmark.tex}}{Raw-label performance on the common \TestRows-hemistich protected cohort. Scores are percentages. \(P_w\) is support-weighted precision and \(R_m\) is macro recall. Subscripts \(w\) and \(m\) denote support-weighted and macro averages. Large and Compact are means over three seeds. Hybrid uses text and phonemes.}{tab:benchmark}
\panel{.99}{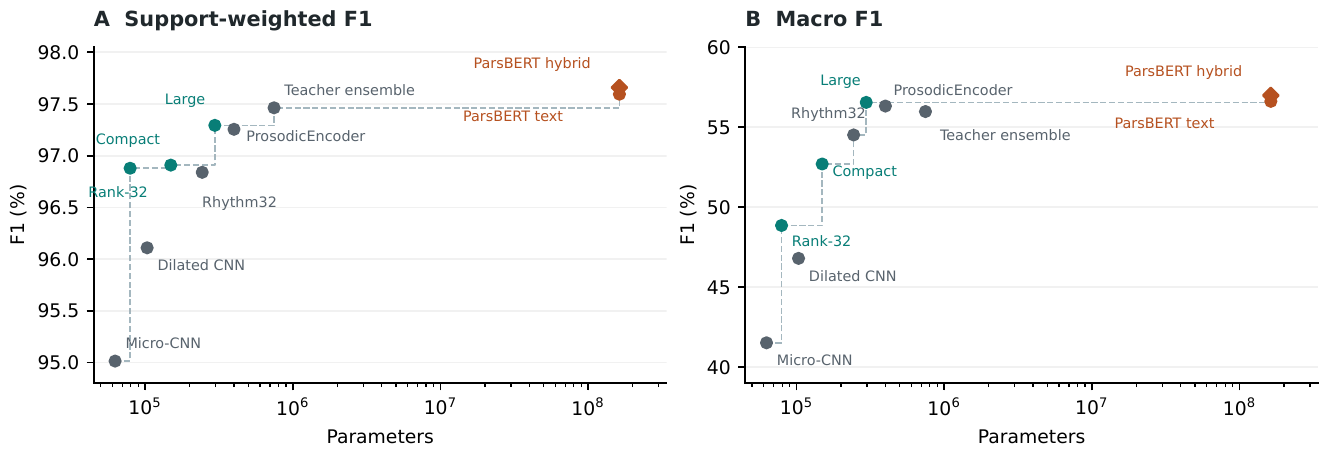}{Test F1 as a function of parameter count. A, support-weighted F1. B, macro F1. The dotted frontier is calculated among written-text predictors. The hybrid result is plotted with a diamond at its full-size parameter count. Both horizontal axes are logarithmic.}{fig:pareto}
\panel{.99}{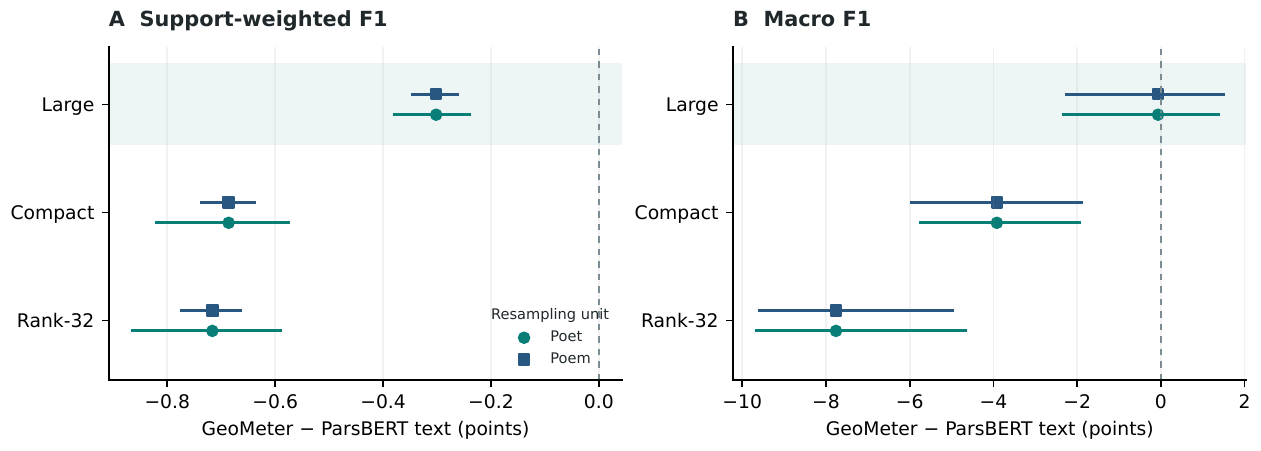}{Paired 95\% intervals for differences from text-only ParsBERT. A, weighted F1. B, macro F1. Circles and squares denote poet and poem block resampling. Intervals condition on the fitted checkpoints. Hybrid supplies an aggregate score in \cref{tab:benchmark}.}{fig:comparison}

The phoneme-assisted Hybrid reproduction supplied the highest support-weighted score among the matched systems. Large scored higher than Compact on both F1 measures in all three matched seeds. Rank-32 was only 0.030 weighted-F1 points below Compact, yet lost 3.843 macro-F1 points. Pooling the three teachers also outperformed each teacher on weighted F1, reaching 97.463\%. Large traded 0.170 points of that score for a smaller parameter count and a single-model prediction.

Additional metrics distinguish how often meter predictions are correct from how many lines of each meter are recovered. GeoMeter Large showed higher macro precision and lower macro recall than text-only ParsBERT in point estimates. The poet-block macro-precision difference was \(\LargePrecisionGap\) points (95\% interval \(\LargePrecisionLo\) to \(\LargePrecisionHi\), Holm-adjusted \(p=\LargePrecisionP\)). This difference does not establish a macro-F1 advantage. The supplement reports complete raw and canonical scores, seed variability, and top-\(k\) accuracy.

The six rule and template adaptations were evaluated on the same hemistichs in the 88-class canonical label space. The Mojiry-inspired induced lexicon reached \InducedWf\% weighted F1 and \InducedAcc\% accuracy, the highest values among the six adaptations. The canonical comparison separates these scores from the raw-ID benchmark and from the original studies' results.

\subsection{Architecture and distillation}
\Cref{fig:factorial,tab:factorial} show the four development results at matched width and training budget. In the factorial, learned transport increased weighted F1 by \ArchitectureHard{} percentage points under hard labels and \ArchitectureDistilled{} points under distillation. Distillation increased weighted F1 by \DistillCNN{} points in the fixed-clock CNN and \DistillGeo{} points in GeoMeter. The difference in differences was \InteractionWf{} weighted-F1 points and \InteractionMf{} macro-F1 points. The interaction is descriptive because the factorial uses one seed. The architecture contrast jointly changes the clock and assignment kernel.

Adaptive multigrid pooling yielded a mean change of \(+0.0147\) weighted-F1 points relative to Gaussian pooling across three development seeds, with gains and losses across fits. The distance-based rival margin also gave a score close to that of the corresponding permuted control. These results offer little evidence that either addition improves recognition beyond the base Gaussian design.

\panel{.99}{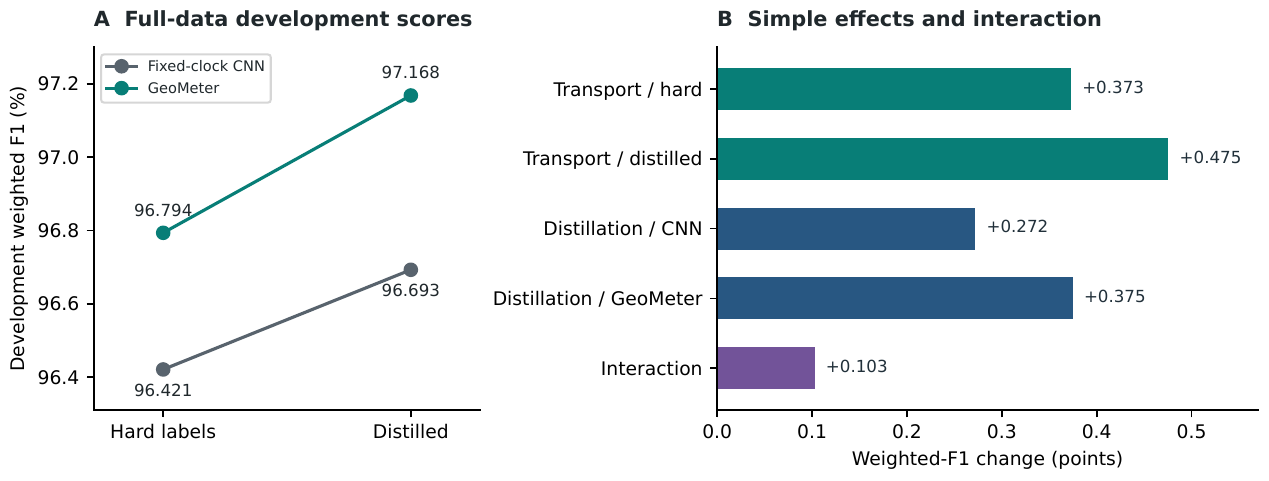}{Architecture and distillation factorial. A, natural-development weighted F1 at the selected checkpoint from each 24-epoch fit. B, simple effects and the difference in differences, in percentage points. All cells use seed 71 and the same optimization budget.}{fig:factorial}
\paperTable{\input{tables/factorial.tex}}{Development F1 after checkpoint selection. Each cell used seed 71 and 24 passes through 2,181,518 hemistichs.}{tab:factorial}

\subsection{Rare meters and confusion}
Class imbalance strongly affects the aggregate score. For Large seed 71, the 23 meter classes with at least 5,000 training lines accounted for 425,076 test hemistichs. Their within-band macro F1 was 94.56\%, versus 17.09\% across the 13 classes with fewer than 25 training lines. The scatter in \cref{fig:frequency} shows that support is informative but leaves substantial differences among individual meters.

Errors among common classes are directional. Large assigned Sari [19] to about 1.0\% of the test lines annotated as Ramal [6]. In the reverse direction, it assigned Ramal [6] to 7.3\% of Sari [19] lines. The two nominal signatures each contain 11 quantity positions. Equal nominal length is consistent with the observed confusion, but the confusion matrix alone cannot identify its cause.

\panel{.99}{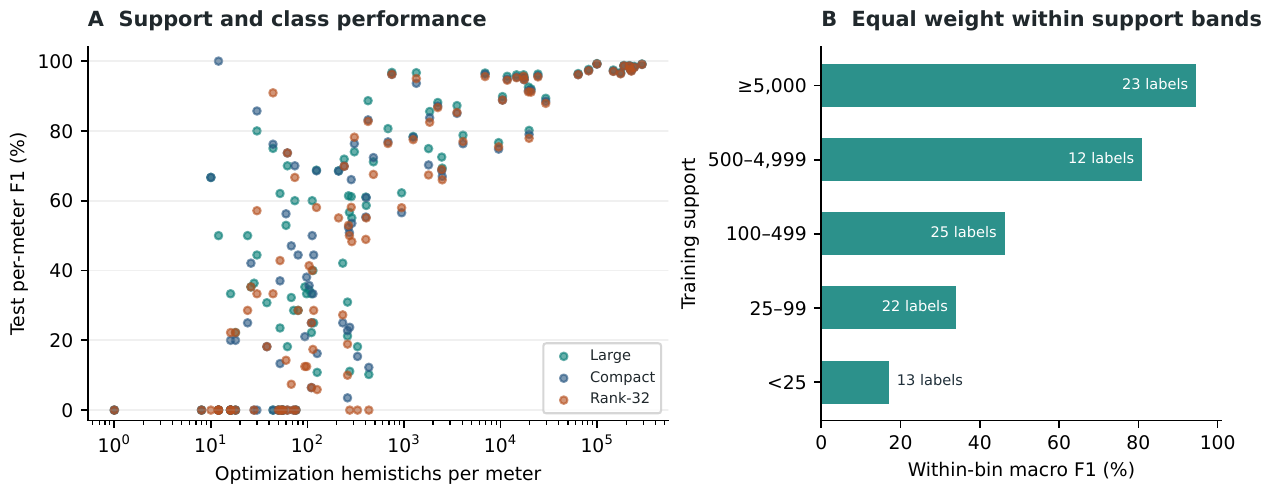}{Per-meter recognition by training support. A, raw-meter F1 for the three GeoMeter sizes, seed 71. B, Large's equal-weighted mean over the reference classes in each support band. The bar labels count classes. The scatter uses a logarithmic support axis.}{fig:frequency}
\panel{.85}{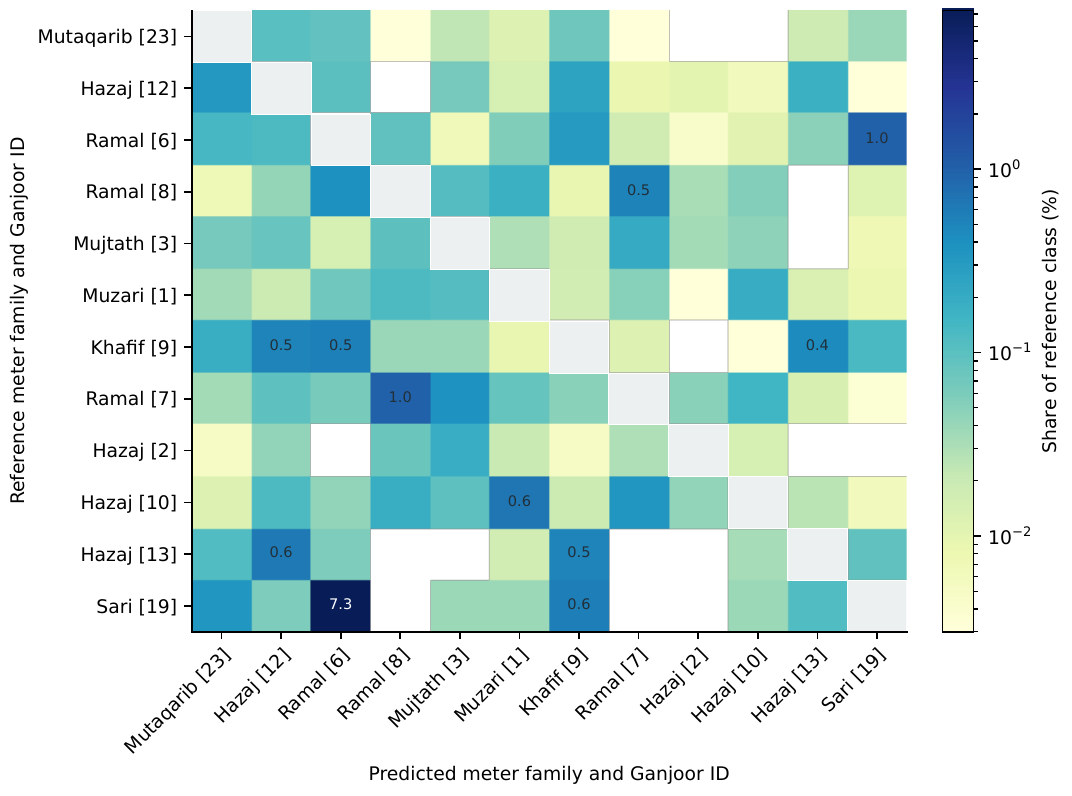}{Directional confusions among the 12 most frequent reference meters for Large seed 71. Each off-diagonal cell is a percentage of the entire reference class, including predictions outside this display. Gray squares mark the omitted correct-prediction diagonal. Family names and Ganjoor IDs preserve distinction between meter forms within a family.}{fig:confusion}

\subsection{Calibration and selective prediction}
Temperature scaling adjusts class confidence while preserving the highest-ranked raw class \cite{guo2017}. For text-only ParsBERT, fitting a temperature on the calibration set reduced test expected calibration error from 1.423\% to 0.603\%. The reliability diagrams in \cref{fig:calibration} show how confidence tracks accuracy for GeoMeter Large and text-only ParsBERT.

At full coverage, GeoMeter Large seed 71 reached \LargeFullAcc\% accuracy on all \TestRows{} lines. Ranking by saved confidence, it reached \LargeHighConfAcc\% among the \LargeHighConfRows{} most confident lines (90\% coverage), with \LargeHighConfAbst{} lines left unclassified. The fixed-coverage results describe the risk of retaining a specified fraction. The saved GeoMeter summaries do not identify a probability cutoff that would attain a given coverage on new data. The supplement also reports a separate analysis of prespecified and calibration-selected cutoffs for text-only ParsBERT, whose calibrated maximum probabilities were retained for both sets.

\panel{.99}{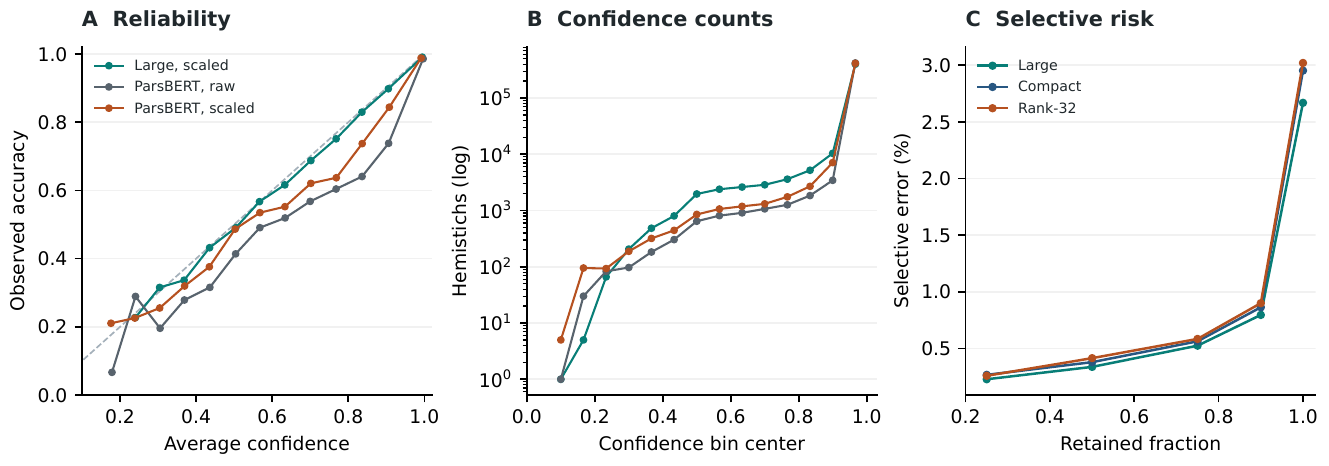}{Confidence diagnostics. A, observed accuracy against mean confidence, omitting bins with fewer than 15 observations. B, confidence-bin counts on a log scale. C, GeoMeter seed-71 error among predictions retained by rank at fixed coverage. A and B show confidence before and after scaling for text-only ParsBERT.}{fig:calibration}

\subsection{Error profiles by input length and meter}
\Cref{fig:robustness} shows weighted F1 by length together with the reference meters that contribute the most errors for GeoMeter Large. The 1--20 character band had lower weighted F1 than the two well-populated middle bands. The corpus contains one hemistich in the 61--160 character band, so its score supplies little information about performance at long lengths.

\panel{.99}{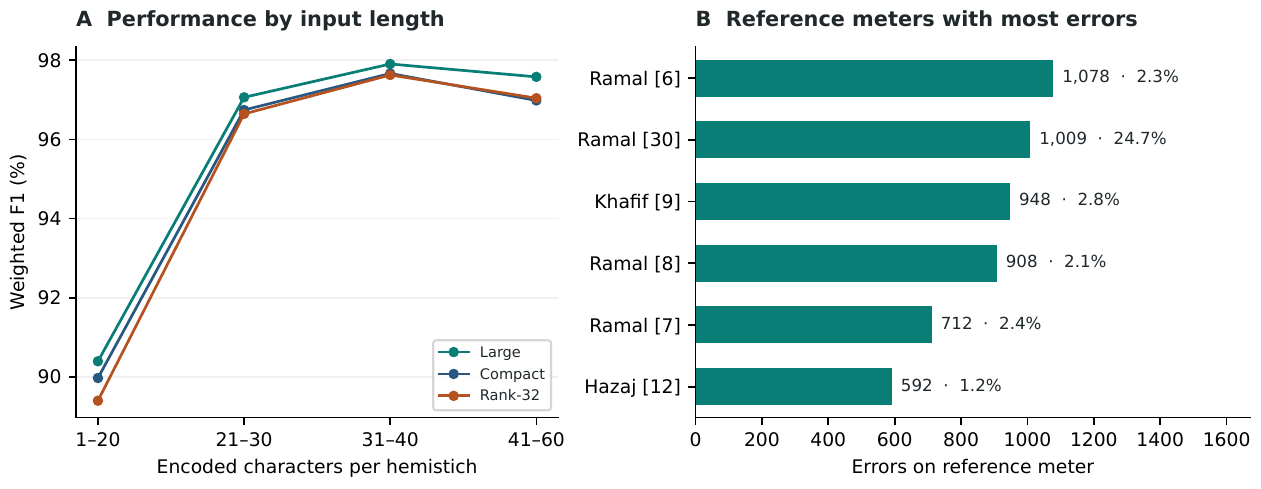}{Error profiles for GeoMeter Large, Compact and Rank-32, seed 71. Left, weighted F1 by encoded input length. Right, meters contributing the most Large errors, with within-meter error rates.}{fig:robustness}

Both models matched Ganjoor on the openings of Hafez's Ghazal 199 and Rumi's \emph{Masnavi} (\cref{tab:classicalExamples}). On a line from Rumi's Ghazal 1521, Large recovered Hazaj [12], while text-only ParsBERT predicted Ramal [30]. The error went in the other direction in Hafez's Ghazal 381. ParsBERT recovered Khafif [9], and Large chose Ramal [30]. Those last two nominal patterns each have 11 positions and differ only at positions six and seven.

\begin{table}[!htbp]
\centering
\caption{Meter recognition on four classical Persian hemistichs. Ganjoor supplies the reference meter. Bold predictions match the reference raw meter ID, shown in brackets after each family name. The excerpts illustrate agreement and errors in both directions.}
\label{tab:classicalExamples}
\begingroup\hypersetup{linkcolor=black,urlcolor=black}
\setlength{\tabcolsep}{6pt}\input{tables/classical_examples}
\endgroup
\end{table}

\subsection{Computational efficiency}
Large occupies 1.21\,MB in its saved weight format. On an RTX~2060 at batch size 128, Compact processed approximately 26,855 hemistichs per second and Large processed 18,496. Rank-32 retained much of Compact's batched throughput with a smaller saved model. The ParsBERT comparisons establish the parameter and accuracy trade-off. The throughput measurements compare compact models on one machine.

\paperTable{\input{tables/efficiency.tex}}{Saved model sizes and batch-128 throughput. CPU and GPU timings use the same development sample. A dash indicates that a same-host measurement is unavailable.}{tab:efficiency}
\panel{.99}{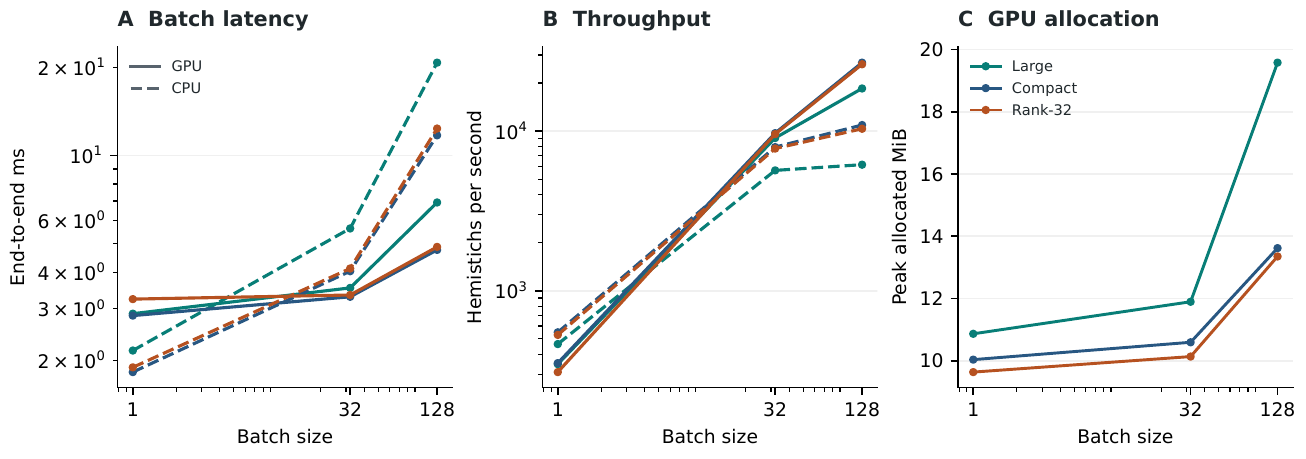}{Measured CPU and RTX~2060 GPU inference by batch size. A, end-to-end batch latency. B, throughput for the same workload. C, peak allocated GPU memory. Solid curves denote GPU, dashed curves CPU. Native CPU precision and GPU FP16 autocast were used on the same development sample.}{fig:efficiency}

\section{Discussion}
A compact character classifier can retain much of the accuracy of pretrained ParsBERT for Persian meter recognition. The remaining \WfGap{}-point weighted-F1 gap favors ParsBERT and can matter in large-scale indexing. The gain in compactness is substantial, and the same-host measurements show that reducing width can raise batch throughput further. Parameter count and measured inference time describe different deployment costs.

The factorial indicates that the phase-based representation contributes even with hard-label supervision. An ordered clock gives contextual features from lines of different lengths a common coordinate, while direct character summaries retain information that pooling can compress. The comparison changes both the clock and the assignment kernel. It therefore supports the combined design and leaves their individual effects open. The modest and variable change from adaptive multigrid pooling also gives little empirical reason to add multiple resolutions at this scale.

Training support mattered more than the small weighted-F1 differences among the top systems suggest. A meter that appears only occasionally contributes little to weighted F1, yet may be central to a study of a particular poetic form. The larger compact model retained more recognition quality across uncommon meters than Rank-32. Temperature scaling and confidence-based selection provide additional information about individual predictions, although calibration and ranking quality need not improve together.

\section{Limitations}
GeoMeter assigns one Ganjoor meter label per hemistich. Its latent events have no explicit syllable or pronunciation targets, and a raw meter ID can distinguish patterns that share a nominal signature. Some reference classes have very few test lines, which makes their individual F1 estimates sensitive to a small number of classifications.

ParsBERT and the architecture factorial each use one training seed, so their intervals and interaction estimates are conditional on those fits. The inference timings characterize the compact predictors on the tested hardware. The comparison with ParsBERT therefore supports a parameter-efficiency claim.

\section{Conclusion}
Learned rhythmic transport places the ordered evidence of a Persian hemistich on a compact event grid. The resulting GeoMeter Large model reached \LargeWf\pct{} weighted F1 on \TestRows{} Ganjoor hemistichs and trailed text-only ParsBERT by \WfGap{} points, with about 0.18\% of its parameters. The matched factorial supports learning the rhythmic grid and distilling the teacher ensemble as complementary choices. The long tail of meter frequencies remains important when deciding where a compact predictor can support literary analysis at scale.

\section*{Data availability}
Ganjoor provides public access to the source poetry and prosodic annotations \cite{ganjoor}. The supplementary material provides per-meter results, model settings and the extended paired comparisons.

{\renewcommand{\bibfont}{\small}\input{main.bbl}}
\end{document}

%% file: tables/values.tex
\newcommand{\LargeWf}{97.293}
\newcommand{\LargeMf}{56.547}
\newcommand{\TextWf}{97.595}
\newcommand{\TextMf}{56.613}
\newcommand{\LargeParams}{296,637}

\newcommand{\ParameterRatio}{549.4}
\newcommand{\WfGap}{0.302}
\newcommand{\WfLower}{-0.378}
\newcommand{\WfUpper}{-0.240}
\newcommand{\WfP}{0.0009}
\newcommand{\MfGap}{-0.067}
\newcommand{\MfLower}{-2.327}
\newcommand{\MfUpper}{1.371}
\newcommand{\MfP}{0.946}
\newcommand{\ErrReduction}{10.4}

\newcommand{\TestRows}{430,576}
\newcommand{\ArchitectureHard}{0.373}
\newcommand{\ArchitectureDistilled}{0.475}
\newcommand{\DistillCNN}{0.272}
\newcommand{\DistillGeo}{0.375}
\newcommand{\InteractionWf}{0.103}
\newcommand{\InteractionMf}{0.518}

%% file: tables/posthoc_values.tex
\newcommand{\LargeFullAcc}{97.331}
\newcommand{\LargeHighConfAcc}{99.204}
\newcommand{\LargeHighConfRows}{387,519}
\newcommand{\LargeHighConfAbst}{43,057}
\newcommand{\InducedWf}{52.131}
\newcommand{\InducedAcc}{44.992}
\newcommand{\LargePrecisionGap}{+5.904}
\newcommand{\LargePrecisionLo}{1.348}
\newcommand{\LargePrecisionHi}{7.549}
\newcommand{\LargePrecisionP}{0.0172}

%% file: tables/cohorts.tex
\begin{tabular}{lrl}
\toprule
Role & Hemistichs & Use \\
\midrule
Optimization & 2,181,518 & Parameter estimation \\
Development & 31,582 & Checkpoint selection \\
Calibration & 9,244 & Confidence temperature \\
Protected test & 430,576 & Final scoring \\
\bottomrule
\end{tabular}

%% file: tables/model_topology.tex
\begin{tabular}{llr}
\toprule
Family & Readout and control & Parameters \\
\midrule
Large & Gaussian, width 73 & 296,637 \\
Compact & Gaussian, width 40 & 149,325 \\
Rank-32 & Low-rank event readout & 79,229 \\
CNN control & Fixed index pooling, width 40 & 149,325 \\
\bottomrule
\end{tabular}

%% file: tables/posthoc_fidelity.tex
\begin{tabular}{@{}>{\raggedright\arraybackslash}p{.20\linewidth}>{\raggedright\arraybackslash}p{.23\linewidth}>{\raggedright\arraybackslash}p{.51\linewidth}@{}}
\toprule
Study & Evidence status & Reproduction scope \\
\midrule
Mojiry et al.\ \cite{mojiry2008} & Partial reconstruction & The full 31-template inventory and the original lexicon and PHP implementation are unavailable. \\
Hamidi et al.\ \cite{hamidi2009,hamidi2011} & Acoustic work & The documented approach uses recordings. The original audio and complete evaluation resources are unavailable for a matched reproduction. \\
Yousefi \cite{mahmudi2023} & Secondary evidence & The primary thesis, implementation, labels and evaluation roster are unavailable. \\
Ferdowsizadeh--Minaei & Dice adaptation & The published information leaves the Dice tokenization and complete evaluation roster unresolved. \\
Shahrestani et al.\ \cite{shahrestani2025} & Matched-roster reproductions & Direct-text and phoneme-assisted Strategy VII fits use separate inputs and training runs. The published P3R scores refer to their original evaluation set. \\
\bottomrule
\end{tabular}

%% file: tables/benchmark.tex
\begin{tabular}{@{}lrrrrrrr@{}}
\toprule
Model & Parameters & Fits & Acc. & $P_w$ & $R_m$ & F1$_w$ & F1$_m$ \\
\midrule
GeoMeter Large & 296,637 & 3 & 97.365 & 97.308 & 52.656 & 97.293 & 56.547 \\
GeoMeter Compact & 149,325 & 3 & 96.998 & 96.910 & 48.748 & 96.909 & 52.696 \\
GeoMeter Rank-32 & 79,229 & 1 & 96.980 & 96.863 & 45.447 & 96.879 & 48.853 \\
Micro-CNN & 62,661 & 1 & 95.196 & 94.975 & 38.060 & 95.013 & 41.518 \\
ProsodicEncoder & 400,072 & 1 & 97.320 & 97.254 & 52.696 & 97.256 & 56.318 \\
Rhythm32 & 243,798 & 1 & 96.920 & 96.849 & 50.538 & 96.839 & 54.512 \\
Dilated CNN & 103,253 & 1 & 96.213 & 96.103 & 43.885 & 96.109 & 46.796 \\
Teacher ensemble & 747,123 & 1 & 97.544 & 97.472 & 52.129 & 97.463 & 55.975 \\
Text-only ParsBERT & 162,976,688 & 1 & 97.639 & 97.593 & 54.578 & 97.595 & 56.613 \\
Hybrid ParsBERT & 162,976,688 & 1 & 97.698 & 97.660 & 55.314 & 97.659 & 56.984 \\
\bottomrule
\end{tabular}

%% file: tables/factorial.tex
\begin{tabular}{lrrrr}
\toprule
Cell & Epochs & Best epoch & Weighted F1 & Macro F1 \\
\midrule
CNN, hard labels & 24 & 15 & 96.421 & 80.691 \\
CNN, distilled & 24 & 20 & 96.693 & 82.233 \\
GeoMeter, hard labels & 24 & 19 & 96.794 & 82.672 \\
GeoMeter, distilled & 24 & 23 & 97.168 & 84.732 \\
\bottomrule
\end{tabular}

%% file: tables/classical_examples.tex
\begin{tabular}{@{}p{.25\linewidth}p{.29\linewidth}p{.37\linewidth}@{}}
\toprule
Ganjoor & GeoMeter Large & Text-only ParsBERT \\
\midrule
\multicolumn{3}{@{}l}{\href{https://ganjoor.net/hafez/ghazal/sh199}{Hafez, Ghazal 199}} \\
\multicolumn{3}{r@{}}{\raisebox{-4pt}{\includegraphics[page=1]{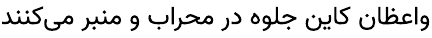}}} \\
Ramal [8] & \textbf{Ramal [8]} & \textbf{Ramal [8]} \\
\addlinespace[3pt]
\multicolumn{3}{@{}l}{\href{https://ganjoor.net/moulavi/shams/ghazalsh/sh1521}{Rumi, Ghazal 1521}} \\
\multicolumn{3}{r@{}}{\raisebox{-4pt}{\includegraphics[page=2]{excerpt_cells.pdf}}} \\
Hazaj [12] & \textbf{Hazaj [12]} & Ramal [30] \\
\addlinespace[3pt]
\multicolumn{3}{@{}l}{\href{https://ganjoor.net/hafez/ghazal/sh381}{Hafez, Ghazal 381}} \\
\multicolumn{3}{r@{}}{\raisebox{-4pt}{\includegraphics[page=3]{excerpt_cells.pdf}}} \\
Khafif [9] & Ramal [30] & \textbf{Khafif [9]} \\
\addlinespace[3pt]
\multicolumn{3}{@{}l}{\href{https://ganjoor.net/moulavi/masnavi/daftar1/sh1}{Rumi, Masnavi, Book I}} \\
\multicolumn{3}{r@{}}{\raisebox{-4pt}{\includegraphics[page=4]{excerpt_cells.pdf}}} \\
Ramal [6] & \textbf{Ramal [6]} & \textbf{Ramal [6]} \\
\bottomrule
\end{tabular}

%% file: tables/efficiency.tex
\begin{tabular}{lrrr}
\toprule
Model & Checkpoint (MB) & CPU lines/s & GPU lines/s \\
\midrule
GeoMeter Large & 1.213 & 6,161 & 18,496 \\
GeoMeter Compact & 0.624 & 10,911 & 26,855 \\
GeoMeter Rank-32 & 0.344 & 10,346 & 26,232 \\
Micro-CNN & 0.257 & 26,495 & 34,389 \\
Teacher ensemble & 3.015 & 2,494 & 12,275 \\
Shahrestani text-only & 651.976 & --- & --- \\
Shahrestani Hybrid & 651.989 & --- & --- \\
\bottomrule
\end{tabular}